\documentclass{article}
\PassOptionsToPackage{numbers,compress}{natbib}
\usepackage[preprint]{unireps_2026}

\usepackage[T1]{fontenc}
\usepackage{amsmath,amsfonts}
\usepackage{booktabs}
\usepackage{tabulary}
\usepackage{enumitem}
\usepackage{nicefrac}
\usepackage{graphicx}
\usepackage[export]{adjustbox}
\usepackage{microtype}
\usepackage{underscore}
\usepackage{url}
\usepackage{hyperref}
\hypersetup{hidelinks}

\newcommand{\op}{\mathcal{T}}
\newcommand{\proj}{\phi}

\newcommand{\R}{\mathbb{R}}

\newcommand{\mat}[1]{\mathbf{#1}}

\title{Hypercomplex Operational Latent Spaces}

\author{%
  Scott H.~Hawley \\
  Hudson Bay Capital Management
  \And
  Joseph P.~Miller \\
  Hudson Bay Capital Management
  \AND
  Eleonora Grassucci \\
  Sapienza University of Rome
  \And
  Danilo Comminiello \\
  Sapienza University of Rome
}

\begin{document}

\maketitle

\begin{abstract}
When learned transformations are applied in sequence, the embedding produced by 
one operator becomes the input to the next, allowing errors to propagate across 
steps. To learn transformations for such sequences from single-step examples, 
we introduce Hypercomplex Operational Latent Spaces (HOpLaS). Building on 
Operational Latent Spaces, HOpLaS combines a learned map into an operational 
space with parameterized hypercomplex (PH) operators that transform real-valued 
embeddings within that space. HOpLaS learns the multiplication rule in a 
hypercomplex domain of dimension $n$, where the order $n$ is a model 
hyperparameter. Experiments on image representations and knowledge graphs test 
repeated application, composition to query relations withheld during training, 
and reuse of a fixed operator with a newly learned input map. We compare HOpLaS 
with PH operators with counterparts using quaternion-based operators, affine 
similarities with orthogonal cores, and dense matrix operators. Results show that 
HOpLaS maintains higher class accuracy than the tested dense and rotation-based 
baselines under repeated image transformations and gives the strongest retrieval 
at longer horizons when a single relation operator is applied repeatedly. Across 
the experiments, multi-step accuracy varies with the choice of operator and can 
also vary across learned representations for the same operator family.
\end{abstract}

\section{Introduction}
% % \vspace{-.1cm}

%We model a transformation \(r\) with a learned operator \(\op_r\) that
%maps an input embedding to a transformed embedding in the same space. In
%a genealogy graph, the parent relation links a person to a parent, and
%the sibling relation links a person to a brother or sister. To retrieve
%aunts and uncles, we apply the operator for the parent relation first and
%the operator for the sibling relation second. We train each operator on
%observed entity pairs for its own relation. In the composition, the sibling
%operator receives the transformed embedding produced by the parent operator.
%Intermediate embeddings can also differ from the inputs seen during training
%when a single operator is applied repeatedly. In either case, fitting the
%observed pairs gives limited evidence about accuracy over multiple steps.

Some models may need to learn latent-space transformations that can be applied in
sequence, either by repeating a single transformation or by composing different
ones. In either case, each step after the first acts on the embedding produced
by the preceding step. Under single-step supervision, each transformation is
trained on embeddings of observed source examples, and in a sequence its input
may deviate from the embedding of the intended intermediate result. Small
errors can propagate and accumulate through successive transformations, so
high single-step accuracy on observed inputs can coexist with inaccurate
multi-step predictions. This issue arises in applications such as trajectory
forecasting, where an early error can affect later state predictions as the
model repeatedly applies a learned transition map~\citep{lusch2018deep}.
In knowledge graphs, an error at an intermediate hop can change the ranking
of candidate entities returned by a multi-hop query~\citep{guu2015traversing}.
These challenges motivate learning a latent space in which the output of each
transformation can serve as a reliable input to the next.

\begin{figure}[!t]
\centering
\includegraphics[width=.97\columnwidth,]{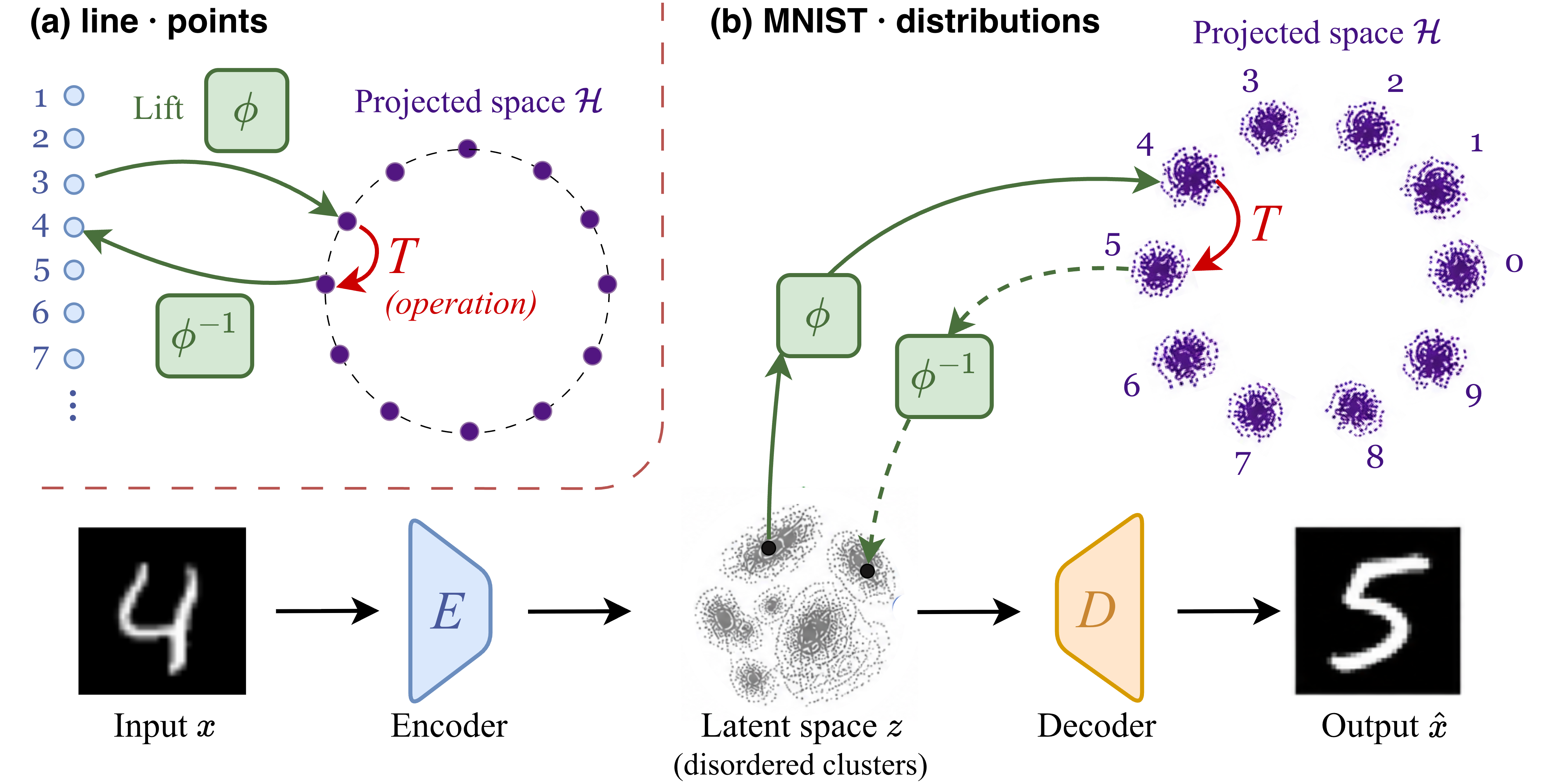}
\caption{\textbf{HOpLaS for a cyclic successor transformation.} A lift
$\proj$ maps an input representation into an operational space, the learned
$\op$ acts there, and a decoder maps the result back for evaluation. (a)
indexed points; (b) latent codes from a frozen MNIST VAE. The circle depicts
the target cycle, not an assumption that the learned embeddings form a
geometric ring.}
\label{fig:arch}
% % \vspace{-.2cm}
\end{figure}

Operational Latent Spaces (OpLaS) address this challenge by jointly
learning a representation and an operator that acts on it~\citep{oplas}.
A learned map, called a \emph{lift}, takes encoded inputs into an
operational space. A separate operator transforms embeddings within
that space, so its output can be passed directly to the next
application. When a task prescribes a structure for successive
transformations, the lift must arrange the embeddings so that the
operator can realize that structure. The accuracy of downstream
predictions that rely on repeated application or composition can
therefore depend on how well the operator and the learned geometry
work together.

To this end, we propose Hypercomplex Operational Latent Spaces (HOpLaS),
which learns hypercomplex operators jointly with
the geometry of the operational space in which successive transformations
act. HOpLaS constructs these operators using multiplication defined in a
hypercomplex domain. This multiplication governs how groups of
embedding coordinates interact during a transformation. Learning these
interactions together with the lift lets the action of the operator
adapt to the geometry of the learned representations. The aim is to
learn transformations whose outputs can serve as reliable inputs to
subsequent transformations. Figure~\ref{fig:arch} illustrates this
construction.

%The weight matrix of a PH operator is a sum of Kronecker products
%\citep{zhang_ph,eleonora_conv_ph}. Each term combines a matrix that mixes
%the $n$ hypercomplex components with a matrix that transforms features
%within each component. In the quaternion parameterization, the mixing
%matrices are fixed by the Hamilton product. PH learns both the mixing
%matrices and the transformations within components. In the composition
%experiments, we evaluate whether composing the learned operators
%reproduces the target transformation defined by the task.

HOpLaS defines its transformation operators through parameterized
hypercomplex (PH) multiplication, in which the order $n$ is a hyperparameter
that specifies the dimension of the hypercomplex domain and the number
of components into which each operational embedding is divided. For a
fixed embedding dimension, varying $n$ changes how the coordinates are
grouped and how the operator can mix them during a transformation. 
The weight matrix of a PH operator is a sum of $n$ Kronecker
products~\citep{zhang_ph,eleonora_conv_ph}. Each term combines a matrix
that mixes the $n$ components with a matrix that transforms features
within each component. In the quaternion parameterization, $n=4$ and
the Hamilton product fixes the mixing matrices. PH learns both the
mixing matrices and the transformations within components. Therefore, in HOpLaS,
these matrices are learned jointly with the lift, so the operator can
adapt its mixing rule to the geometry of the learned representations.
%In the composition experiments, we evaluate whether composing the
%learned operators reproduces the target transformation specified by
%the task.

%On the cyclic MNIST task, PH maintains high accuracy in predicting the
%expected digit class over repeated applications. On the synthetic
%genealogy graph, PH compositions rank the target relation first, while
%rotations achieve the highest two-hop entity retrieval MRR. When we refit
%the same rotation family on frozen entity embeddings, two-hop MRR is
%higher on embeddings learned with rotations than on those learned with PH.
%In a separate experiment, we reuse a frozen PH operator trained on MNIST by
%fitting a new lift for Fashion-MNIST.

We evaluate learned operators under repeated application, composition,
and reuse across representations. On synthetic points and MNIST
embeddings, we study cyclic successors and reflections, including
whether the two operators can share a lift. We test reuse on
Fashion-MNIST by fitting a new lift for an operator trained on MNIST
and held fixed. The knowledge graph experiments cover single-hop link
prediction on WN18RR and FB15k, repeated hypernym traversal on WN18RR,
composition for withheld relations on a synthetic genealogy graph,
and logical query composition on FB15k-237. HOpLaS retains higher class 
accuracy than the tested dense and rotation-based baselines at the 
longest horizon on cyclic MNIST. On WN18RR, it achieves the best 
retrieval performance at longer horizons when the hypernym operator is 
applied repeatedly. The relative performance of operator families 
varies across tasks, and the geometry controls show that two-hop 
retrieval can also vary when the same operator family is fitted to 
different sets of frozen entity embeddings. Code and configurations are 
available online.\footnote{%
  \url{https://github.com/drscotthawley/hoplas}
}

Our contributions are threefold. (i) We introduce HOpLaS, which
extends OpLaS by defining transformation operators through learned
PH multiplication and training them jointly with the lift.
(ii) Within a common operational-space framework, we compare
operator families under repeated application and composition for
targets withheld during training, using one-step fit as a reference.
We also test reuse across datasets by fitting a new lift for a
frozen operator. (iii) We show that operators with comparable
single-step scores can differ in multi-step performance, and that
two-hop retrieval can vary when the same operator family is refitted
to different sets of frozen entity embeddings.

\section{Related Work}
\paragraph{Latent transformations.}
For compact commutative Lie groups, pairs of transformed observations
can be used to learn how transformations act in latent space
\citep{cohen2014irreps}. The same group-theoretic perspective defines
disentanglement through subgroup actions on separate factors of a
representation \citep{higgins2018definition}. In the study of nonlinear
dynamics, Koopman methods seek observables that evolve linearly
\citep{koopman1931hamiltonian,lusch2018deep}. Operational Latent Spaces
(OpLaS) \citep{oplas} use a learned lift to support a cyclic successor
transformation through FiLMR, which combines feature-wise linear
modulation (FiLM) \citep{perez2018film} with a rotation. HOpLaS builds on
this construction to compare how operators with different
parameterizations behave when applied repeatedly or composed after
training with one-step supervision.

\paragraph{Hypercomplex parameterizations.}
Quaternion neural layers share weights across four components according
to the Hamilton multiplication table \citep{zhu2018quaternion}.
Parameterized hypercomplex (PH) multiplication generalizes this approach
by allowing the dimension $n$ of the hypercomplex domain to be chosen as
a hyperparameter and learning the multiplication rule from data
\citep{zhang_ph}. PH layers parameterize the weight matrix as a sum of
Kronecker products \citep{zhang_ph}. The same parameterization has been
extended to convolutional layers \citep{eleonora_conv_ph}. This form of
weight sharing provides an inductive bias \citep{danilo_survey} and
motivates our comparison of HOpLaS with dense matrix counterparts.
Dual quaternions have been used to model rotation and translation in
3D rigid-motion learning \citep{vieira2023dualquaternion} and to represent
spatial sound fields in Ambisonics arrays \citep{grassucci2023dualambisonics}.
They have also been used to parameterize relations in knowledge graph
embeddings \citep{cao2021duale}.

\paragraph{Relational and logical composition.}
In word embeddings, relation-specific vector offsets can encode
analogical relationships~\citep{mikolov2013linguistic}.
Knowledge-graph embeddings model relations as translations
\citep{bordes2013transe}, complex rotations
\citep{sun2019rotateknowledgegraphembedding}, or quaternion products
\citep{zhang2019quaternion}. Composing relation maps along a path lets
a model answer multi-hop queries \citep{guu2015traversing}. For logical
queries, existing methods embed queries as points, boxes, or beta
distributions \citep{hamilton2018embedding,ren2020query2box,ren2020beta},
or combine link-prediction scores using fuzzy logic and search
\citep{arakelyan2021complex}. In the graph experiment, we fit relation
operators on individual edges and compose them along two-hop paths to
retrieve entities for target relations withheld during training. In the
second experiment, we compose learned intersection and negation operators
using a De Morgan identity to answer union queries withheld during
training.

\section{Methodology}

\subsection{Problem Formulation}

A one-step training example $(x,r,x')$ consists of a source input $x$,
a transformation index $r$, and the corresponding target $x'$.
A representation map $e$ produces $\mathbf{z}=e(x)$ and
$\mathbf{z}'=e(x')$ in $\R^{d_z}$, where $d_z$ is the representation
dimension. A learned lift $\proj:\R^{d_z}\to\mathcal{H}$ maps them to
$\mathbf{h}=\proj(\mathbf{z})$ and $\mathbf{h}'=\proj(\mathbf{z}')$,
where $\mathcal{H}=\R^d$ is the operational space of dimension $d$.
The one-step matching objective encourages the operator
$\op_r:\mathcal{H}\to\mathcal{H}$ to satisfy
\begin{equation}
    \op_r(\mathbf{h}) \approx \mathbf{h}'.
    \label{eq:atomic}
\end{equation}
For images, $e$ is the encoder of a frozen variational autoencoder
(VAE). In end-to-end knowledge-graph embedding, $e$ looks up a learned
entity embedding. When we omit the lift, $\op_r$ acts directly on the
input representations, with $d=d_z$. Where reconstruction is required,
a learned decoder $\psi:\mathcal{H}\to\R^{d_z}$ maps operational
embeddings back to representation space.

We use one-step fit as a reference for evaluating operator reuse.
For an integer $k>1$, $\op_r^k$ denotes $k$ successive applications
of the same operator. On cyclic tasks, we compare the decoded class
after these applications with the expected class and measure coverage
across output classes. At full-cycle horizons, we count a return when
the decoded class matches the input class. For two-hop retrieval, we
compose operators trained on individual edges to rank entities for
target relations withheld during training. Separate diagnostics test
which relation a product represents, whether an edge is corrupted,
and which entity types fall within the domain of a rule. In the
cross-domain experiment, we keep the operator trained on MNIST fixed
and fit a new lift for Fashion-MNIST. In the logical-query experiment,
we answer union queries withheld during training by composing learned
intersection and negation operators.

\subsection{Model and Training}

\begin{table}[!t]
\centering
\caption{Trainable parameters per operator in dimension $d$, including
bias where used. Here $\rho$ is the rank bound of the exponential-map FiLMR generator,
and $n$ is the dimension of the hypercomplex domain.}
\label{tab:ladder}
\footnotesize
\setlength{\tabcolsep}{2pt}
\begin{tabular*}{\linewidth}{@{\extracolsep{\fill}}llll@{}}
\toprule
Operator & Parameterization & Parameters & Constraint or sharing \\
\midrule
Exponential-map FiLMR & Eq.~\eqref{eq:filmr-expm} & $\rho d+2$
    & Generator rank $\leq\rho$, orthogonal core \\
Quaternion & Eq.~\eqref{eq:PH}, $n=4$ & $d^2/4+d$
    & Fixed Hamilton mixing \\
Dense matrix & $\mat{W}\in\R^{d\times d}$, applied twice & $d^2$
    & Shared matrix across both applications \\
\textbf{PH-$\boldsymbol{n}$} & Eq.~\eqref{eq:PH} & $n^3+d^2/n+d$
    & Learned Kronecker factors \\
\bottomrule
\end{tabular*}
\end{table}

\paragraph{Operators.}
\label{sec:operators}
Table~\ref{tab:ladder} summarizes the four parameterizations of
$\op_r$ in Eq.~\eqref{eq:atomic}. Exponential-map FiLMR combines a
learned scalar gain and offset with a rotation. We construct the rotation with
a matrix exponential in place of the rotation parameterization
used in OpLaS \citep{oplas,aguilera2004rot}. Let $\rho$ be a
positive even integer that bounds the rank of the generator, and
let $\mat{U},\mat{V}\in\R^{(\rho/2)\times d}$ be learned matrices.
The skew-symmetric generator $\mat{K}$ and rotation matrix
$\mat{W}$ are
\begin{equation}
    \mat{K}=\mat{U}^{\top}\mat{V}-\mat{V}^{\top}\mat{U},
    \qquad
    \mat{W}=\exp(\mat{K}).
    \label{eq:filmr-expm}
\end{equation}
With a learned scalar gain $\gamma$, a learned scalar offset
$\beta$, and a row vector $\mathbf{1}$ of $d$ ones, the FiLMR
map is $\op_r(\mathbf{h})=(\gamma\mathbf{h}+\beta\mathbf{1})\mat{W}$
for a row vector $\mathbf{h}$. For $\gamma\neq 0$, this map is an
affine similarity that scales pairwise distances by $|\gamma|$.

The quaternion and PH operators express the weight matrix as
\begin{equation}
    \mat{W}=\sum_{i=1}^{n}\mat{A}_i\otimes\mat{S}_i,
    \label{eq:PH}
\end{equation}
where $n$ is the dimension of the hypercomplex domain and divides $d$.
In term $i$, $\mat{A}_i\in\R^{n\times n}$ mixes the $n$ components,
$\mat{S}_i\in\R^{(d/n)\times(d/n)}$ transforms features within each
component, and $\otimes$ denotes the Kronecker product. The quaternion
operator fixes $n=4$ and uses the Hamilton multiplication table to fix
the matrices $\mat{A}_i$, while learning the matrices $\mat{S}_i$
\citep{zhu2018quaternion}. PH treats $n$ as a hyperparameter and learns
both sets of matrices \citep{zhang_ph}. Both operators include a learned
bias. When the PH mixing matrices are shared across graph relations,
their parameters are counted once for the model.

The dual-quaternion counterpart uses eight real components. It
fixes the mixing coefficients to the dual-quaternion product and learns
the feature transformations within each component. PH-8 also uses
$n=8$ and learns its mixing coefficients. DualE uses dual quaternions
to score knowledge-graph triples \citep{cao2021duale}.

The dense matrix operator learns a single weight matrix
$\mat{W}\in\R^{d\times d}$. Each call applies this matrix twice,
giving the map $\mathbf{h}\mapsto\mathbf{h}\mat{W}^{2}$.
%In the MNIST repeated-application experiments we use a clipped variant that divides $\mat{W}$ by its largest singular value whenever that value exceeds 1, so that repeated application cannot increase the norm of the representation.
For MNIST, a clipped variant rescales $\mat{W}$ so that its largest singular value is at most 1.
For PH, the matrices $\mat{S}_i$ contribute $d^2/n$ trainable
weights and the matrices $\mat{A}_i$ add $n^3$ weights. In the
MNIST configuration ($d=16$, $n=8$), PH has 544 weights before
bias and the dense matrix has 256 trainable weights. Four of the
eight $\mat{S}_i$ can form a basis for the $2\times2$ blocks,
so PH can represent any $16\times16$ weight matrix in this
configuration.

\paragraph{Losses.}
Consider a batch of $N$ one-step examples $(x_i,r_i,x_i')$,
indexed by $i=1,\ldots,N$. Using the lifted source and target
representations $\mathbf{h}_i$ and $\mathbf{h}'_i$ from
Eq.~\eqref{eq:atomic}, we denote the transformed embedding by
$\mathbf{u}_i=\op_{r_i}(\mathbf{h}_i)$ and its target by
$\mathbf{v}_i=\mathbf{h}'_i$. The matching loss
$\mathcal{L}_{\mathrm{Sim}}$ uses mean squared error averaged over
examples and coordinates, or mean cosine dissimilarity in selected
knowledge-graph configurations. The main one-step training objective is
\begin{equation}
    \begin{aligned}
    \mathcal{L}
    &= (1-\lambda_{\mathrm{reg}})
    \big(
        \lambda_{\mathrm{sim}}\mathcal{L}_{\mathrm{Sim}}
        + \lambda_{\mathrm{mom}}\mathcal{L}_{\mathrm{Mom}}
        + \lambda_{\mathrm{neg}}\mathcal{L}_{\mathrm{NCE}}
        + \lambda_{\mathrm{inv}}\mathcal{L}_{\mathrm{Inv}}
    \big) \\
    &\quad + \lambda_{\mathrm{reg}}\mathcal{L}_{\mathrm{reg}}
        + \lambda_{\mathrm{rec}}\mathcal{L}_{\mathrm{Recon}}.
    \end{aligned}
    \label{eq:loss}
\end{equation}
The coefficients $\lambda_{\mathrm{sim}}$, $\lambda_{\mathrm{mom}}$,
$\lambda_{\mathrm{neg}}$, $\lambda_{\mathrm{inv}}$,
$\lambda_{\mathrm{reg}}$, and $\lambda_{\mathrm{rec}}$ weight
the loss terms and are set for each experiment.

\begin{figure}[!t]
\centering
\newcommand{\figTwoPanelWidth}{.326\linewidth}
\newcommand{\figTwoPanel}[2]{%
  \makebox[\figTwoPanelWidth][c]{%
    \adjustbox{trim={#1},clip,totalheight=\dimexpr\figTwoPanelWidth/2\relax}{%
      \includegraphics{images/#2}}}%
}
\newcommand{\figTwoImagePanel}[1]{\figTwoPanel{0 {.5\height} 0 0}{#1}}
% Extract the last five complete digit rows from each panel of the montage.
% Crop offsets are measured in pixels in the original 1228 x 467 image.
\newcommand{\figTwoDihedralPanel}[2]{%
  \figTwoPanel{{\dimexpr\width*#1/1228\relax} {\dimexpr\height*3/467\relax}
    {\dimexpr\width*#2/1228\relax} {\dimexpr\height*277/467\relax}}%
    {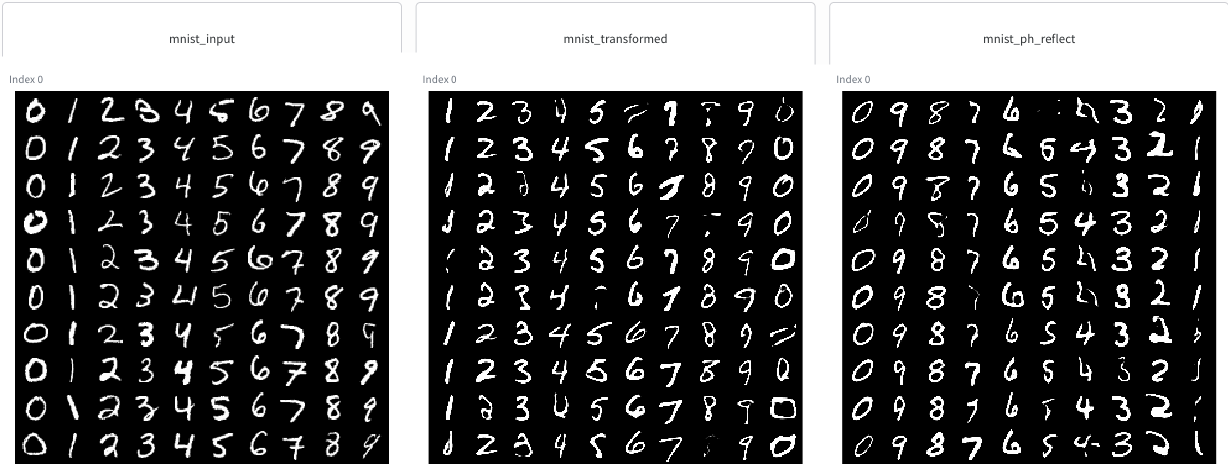}%
}
\setlength{\tabcolsep}{0pt}
\begin{tabular*}{\linewidth}{@{\extracolsep{\fill}}ccc@{}}
\figTwoImagePanel{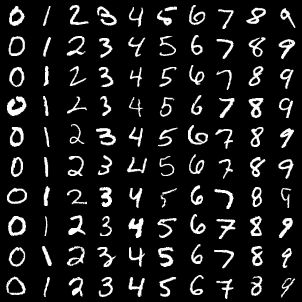} &
\figTwoImagePanel{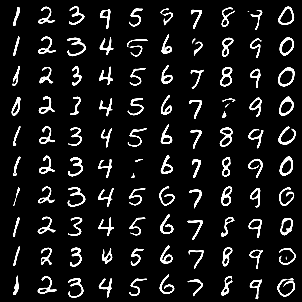} &
\figTwoImagePanel{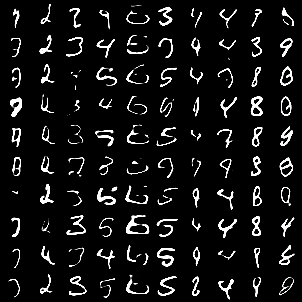} \\
\scriptsize (a) input digits &
\scriptsize (b) PH-8: $\op(\mathbf{h})$ decoded &
\scriptsize (c) exponential-map FiLMR \\[3pt]
\figTwoDihedralPanel{15}{839} &
\figTwoDihedralPanel{429}{426} &
\figTwoDihedralPanel{842}{12} \\
\multicolumn{3}{c}{\scriptsize (d) dihedral: input / successor / reflection, trained jointly} \\[3pt]
\multicolumn{3}{c}{%
  \figTwoImagePanel{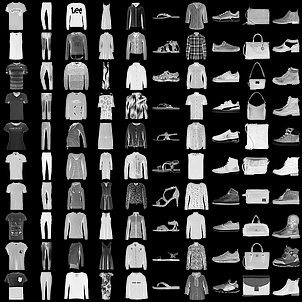}%
  \hspace{.011\linewidth}%
  \figTwoImagePanel{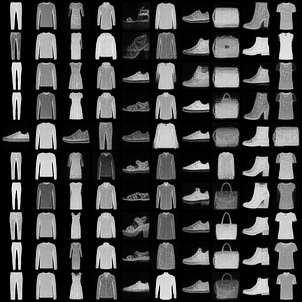}} \\
\multicolumn{3}{c}{\scriptsize (e) PH-8 reused for Fashion-MNIST: input / transformed}
\end{tabular*}
\caption{\textbf{Decoded test examples.} Panels (a)--(c) show the first five
MNIST test inputs per class and the decoded one-step successors for both
operators on those same inputs. PH-8 produces
mostly recognizable successors, while exponential-map FiLMR produces
visibly deformed outputs. (d) Successor and reflection trained jointly.
(e) Fashion-MNIST inputs and decoded outputs after learning a new lift
for the frozen MNIST PH-8 operator.}
\label{fig:grids}
% % \vspace{-.2cm}
\end{figure}

We use a magnitude-only variant of Sketched Isotropic Gaussian
Regularization (SIGReg) \citep{balestriero2025lejepa}.
For a batch of $B$ embeddings $\mathbf{y}_1,\ldots,\mathbf{y}_B$,
sample $M$ random unit directions $\mathbf{a}_j\in\R^d$,
indexed by $j=1,\ldots,M$. The empirical characteristic function
of the projection along $\mathbf{a}_j$ at frequency $t\in\R$ is
$\widehat{\chi}_j(t)=B^{-1}\sum_{b=1}^{B}
\exp(\mathrm{i}t\langle\mathbf{y}_b,\mathbf{a}_j\rangle)$,
where $\mathrm{i}$ is the imaginary unit and
$\langle\cdot,\cdot\rangle$ denotes the Euclidean inner product.
The regularizer for this batch is
\begin{equation}
    \mathcal{S}_{\mathrm{mag}}(\mathbf{y}_1,\ldots,\mathbf{y}_B)
    = \sum_{j=1}^{M}\int_{\R}
      \bigl(\lvert\widehat{\chi}_j(t)\rvert-e^{-t^2/2}\bigr)^2
      e^{-t^2/2}\,\mathrm{d}t .
    \label{eq:sigreg}
\end{equation}
The magnitude comparison is translation invariant. For the image tasks,
$\mathcal{L}_{\mathrm{reg}}$ averages the values of
$\mathcal{S}_{\mathrm{mag}}$ on the transformed and target embeddings.
For single-hop knowledge-graph training with this regularizer, we apply
it to a sample of entity embeddings in the space where the relation
operators act. When enabled, the moment-matching loss
$\mathcal{L}_{\mathrm{Mom}}$ penalizes differences in means and
covariances between transformed and target embeddings. We group
the pairs by source class for images and by relation for knowledge graphs.

The contrastive term uses cosine InfoNCE \citep{infoNCE,NCE}.
For each transformed embedding, its paired target is the positive
and the other targets in the batch are candidate negatives.
\begin{equation}
    \mathcal{L}_{\mathrm{NCE}}
    = -\frac{1}{N}\sum_{i=1}^{N}
    \log
    \frac{\exp\!\big(\cos(\mathbf{u}_i,\mathbf{v}_i)/\tau\big)}
         {\sum_{j=1}^{N}
          \exp\!\big(\cos(\mathbf{u}_i,\mathbf{v}_j)/\tau\big)}.
    \label{eq:nce}
\end{equation}
Here $\cos(\cdot,\cdot)$ denotes cosine similarity, $\tau>0$ is
the temperature, and $j$ indexes the targets in the batch.

For selected knowledge-graph experiments, the inverse-consistency
term $\mathcal{L}_{\mathrm{Inv}}$ measures the mean squared error
between $\op_{r_i^{-1}}(\mathbf{u}_i)$ and $\mathbf{h}_i$, where
$r_i^{-1}$ indexes the inverse relation associated with $r_i$.
The reconstruction term $\mathcal{L}_{\mathrm{Recon}}$ uses $\psi$
to recover the source and target representations from their lifted
embeddings and uses the same dissimilarity as the matching loss.

%\newpage

\begin{figure}[!t]
\centering
\makebox[\linewidth][c]{%
  \includegraphics[width=.48\linewidth]{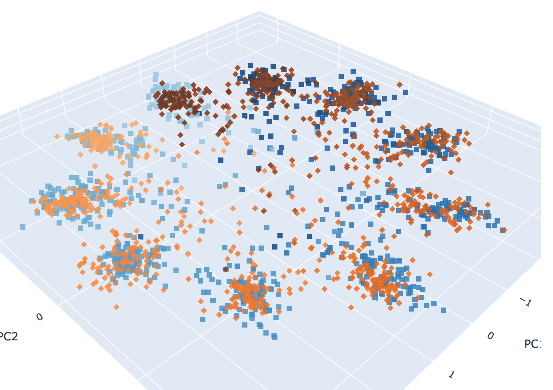}%
  \hspace{.01\linewidth}%
  \adjustbox{trim=0 0 {.225\width} 0,clip,width=.48\linewidth}{%
    \includegraphics{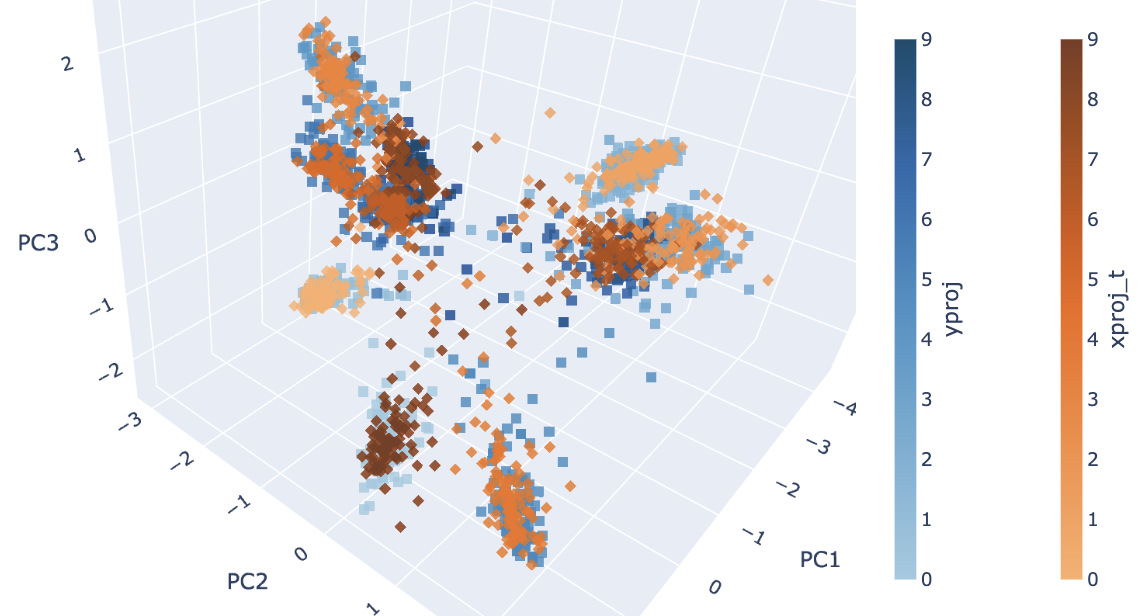}}%
}
\caption{\textbf{PCA views of MNIST successor embeddings.}
Left: exponential-map FiLMR with rank bound 8. Right: PH-8. Both
configurations omit unit normalization. Blue shows lifted embeddings,
and orange shows their one-step transforms.}
\label{fig:mnist_emb}
\end{figure}

\section{Experiments}
We evaluate learned operators under repeated application, composition,
and reuse. We first test cyclic successor transformations and assess
whether an operator trained on MNIST can be reused on Fashion-MNIST.
We then examine whether successor and reflection operators can share a
lift. Finally, the knowledge graph experiments cover single-hop retrieval,
repeated relation traversal, relation composition, and logical query
composition.

\subsection{Cyclic Transformations}
\label{sec:ring}

\paragraph{Synthetic setup.}
Let $m$ denote the number of ordered positions or classes. For an input
index $i\in\{0,\ldots,m-1\}$, the one-step training target is
$(i+1)\bmod m$, and the expected index after $k$ applications is
$(i+k)\bmod m$. Following OpLaS \citep{oplas}, we lift points on an
ordered line into $\mathcal{H}$ (Figure~\ref{fig:arch}(a)). In the noisy
setup, independent perturbations are added to source and target points.
In higher-dimensional noisy configurations, PCA shows two nearly
concentric rings for the lifted points and their transforms, meeting
at two points.
We use the magnitude-only variant of SIGReg \citep{balestriero2025lejepa}
defined in Section~\ref{sec:operators}, Eq.~\eqref{eq:sigreg}, and test
configurations with and without unit normalization. Moment matching
penalizes differences in group means and covariances
(Appendix~\ref{sec:loss-details}, Eq.~\eqref{eq:mommatch}).

\begin{figure}[!t]
\centering
\includegraphics[width=.95\columnwidth,]{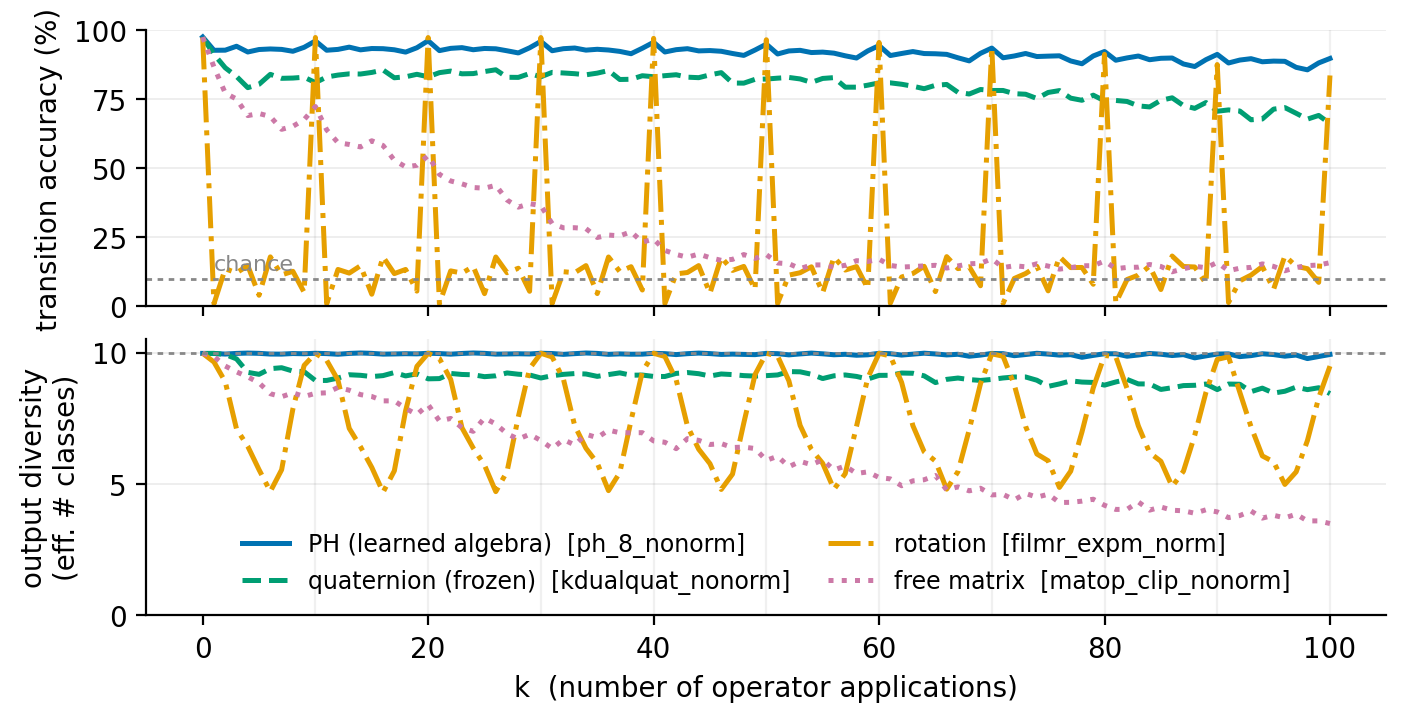}
\caption{Repeated application through $k=100$ on the ten-class MNIST
successor task. Top: decoded-class accuracy against the expected class
after $k$ applications (chance 10\%). Bottom: class coverage, measured
as the effective number of predicted classes. 
Exponential-map FiLMR uses
unit normalization. PH-8, dual quaternion, and the clipped dense matrix
use no unit normalization. 
%Table~\ref{tab:opk-grid} summarizes behavior through $k=100$.
}
\label{fig:opk-all}
% % \vspace{-.2cm}
\end{figure}

\clubpenalty=0 \widowpenalty=0
\paragraph{MNIST setup.}
A frozen VAE encodes the source digit and an independently sampled digit
from its successor class (Figure~\ref{fig:arch}(b)). At evaluation, we
apply the learned operator $k$ times in $\mathcal{H}$, then decode and
classify the final image. Decoded-class accuracy is the fraction of outputs
assigned to the expected class. Class coverage is the effective number of
predicted classes, $\exp(H)$, where $H$ is the entropy of the predicted-label
distribution. On MNIST, the effective number of predicted classes is 1
when all predictions fall in the same class and 10 when predictions are
evenly distributed across classes. Figure~\ref{fig:grids}(a)--(c) shows mostly recognizable
one-step successors for PH-8 and visibly deformed outputs for
exponential-map FiLMR. In the PCA projections in
Figure~\ref{fig:mnist_emb}, the exponential-map FiLMR embeddings form an
approximately ring-shaped arrangement, and the PH-8 embeddings are
concentrated in several distinct groups.
The FiLMR configuration in Figure~\ref{fig:mnist_emb} omits unit
normalization, while the FiLMR curve in Figure~\ref{fig:opk-all} uses it.

\paragraph{Repeated application.}
Figure~\ref{fig:opk-all} compares the evaluated configurations at common
steps through $k=100$. PH-8 maintains accuracy close to 90\% and coverage
of roughly 9--10 effective classes. Dual quaternion accuracy declines
gradually. Exponential-map FiLMR shows accuracy peaks at full-cycle
horizons, and the clipped dense matrix approaches chance accuracy
(10\%). Table~\ref{tab:opk-grid} compares class return, accuracy, and
coverage at $k=100$.

\paragraph{Fashion-MNIST reuse.}
We freeze PH-8 trained on MNIST and train only a new lift that maps
32-dimensional Fashion-MNIST VAE representations to its 16-dimensional
input (Figure~\ref{fig:grids}(e)). The configuration reaches 0.87
decoded-class accuracy, with an encode--decode reference accuracy of
0.92. Accuracy across the sweep ranges from 0.83 to 0.90.

%\newpage

\begin{table}[!t]
\centering
\caption{Repeated application at $k=100$ on the MNIST successor task.
Accuracy and coverage are approximate readings from Figure~\ref{fig:opk-all}.
Class return records whether the decoded class matches the input class at
the full-cycle horizon. Latent-state recovery is a separate criterion.
Class coverage is the effective number of predicted classes.}
\label{tab:opk-grid}
\begin{tabular*}{\linewidth}{@{\extracolsep{\fill}}lcccc@{}}
\toprule
Operator & Unit norm & Class return & Class acc. $\uparrow$ & Class coverage $\uparrow$ \\
\midrule
Exponential-map FiLMR & yes & yes & 85\% & 9.5 \\
Dual quaternion & no & yes & 65\% & 8.5 \\
Clipped dense matrix & no & no & 15\% & 3.5 \\
\textbf{PH-8} & \textbf{no} & \textbf{yes} & \textbf{90\%} & \textbf{10} \\
\bottomrule
\end{tabular*}
\end{table}

\subsection{Dihedral Transformations}
\label{sec:dihedral}

We extend the cyclic successor task to test whether two operators can act
on the same lifted representation. For an index $i$ among $m$ positions or
classes, the successor maps $i$ to $(i+1)\bmod m$ and reflection maps $i$ to
$(-i)\bmod m$. Let \(s\) denote the target successor map and \(f\) the
target reflection. The relation \(f \circ s \circ f = s^{-1}\) expresses
how reflection reverses the direction of the cycle. These transformations
generate the dihedral group of order
$2m$ on the indices. For $m=12$, the successor corresponds to transposition
by one semitone and reflection to pitch-class inversion. In the joint
training setup, the two operators share a lift and receive one-step
supervision for their respective targets. Figure~\ref{fig:grids}(d) shows
decoded examples of both transformations on MNIST. 
After 400 epochs, all three PH orders tested showed lower matching error
between the predicted and target reflection embeddings with a contrastive
loss weight of \(\lambda_{\mathrm{neg}}=0.03\) than with
\(\lambda_{\mathrm{neg}}=0\) (Table~\ref{tab:neg-lever-dihedral}), with
reductions of about 40\% across the three orders.

In a separate reflection-only ablation on the ordered line, the \(d=16\)
configuration without unit normalization mapped reflection pairs to
nearly identical embeddings. The operator could therefore achieve low
one-step error while leaving those embeddings almost unchanged
(Table~\ref{tab:nd-ladder} in the supplementary material).

%\newpage

\subsection{Knowledge Graph Embeddings (KGE)}
\label{sec:kge}

Each entity has a learned embedding and each relation a learned
operator. We apply the query relation's operator to the source embedding
and rank candidates by similarity to the result (Figure~\ref{fig:kge-diag}).
Filtered evaluation excludes other known correct answers.

\begin{table}[!t]
\centering
\caption{Filtered single-hop link prediction on WN18RR.
PH-4 results are averaged over three seeds. For QuatE, we report
QuatE$^{3}$, the variant with the highest WN18RR MRR in the
original study \citep{zhang2019quaternion}.}
\label{tab:wn18rr-key}
\begin{tabular}{lccccc}
\toprule
Model & MRR $\uparrow$ & H@1 $\uparrow$ & H@3 $\uparrow$ & H@10 $\uparrow$ & MR $\downarrow$ \\
\midrule
QuatE & 0.488 & 0.438 & 0.508 & 0.582 & 2314 \\
\textbf{PH-4} & \textbf{0.519} & \textbf{0.470} & \textbf{0.538} & \textbf{0.616} & \textbf{1542} \\
\bottomrule
\end{tabular}
\end{table}

\begin{figure}[!t]
    \centering
    \includegraphics[width=\linewidth]{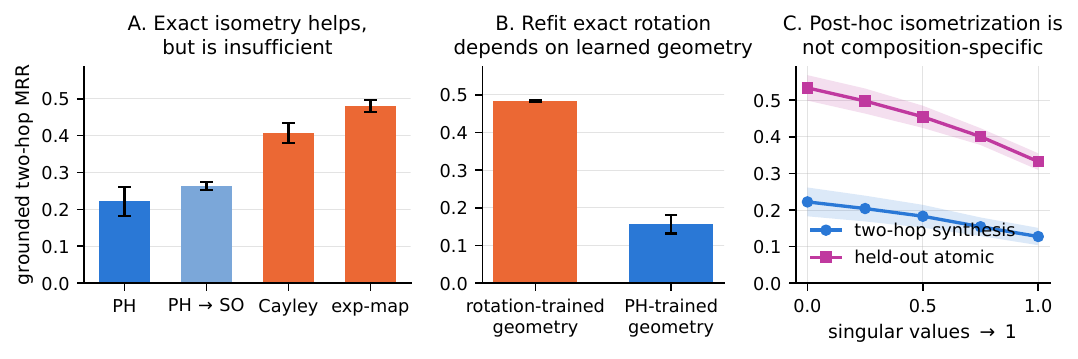}
    % % \vspace{-.4cm}
    \caption{Geometry controls on genealogy at $d=64$ (mean $\pm$ s.d.,
    five seeds). Left: two-hop MRR on held-out relations for the
    orthogonality configurations. Middle: rotation refits on frozen
    rotation-trained or PH-trained embeddings. Right: held-out single-hop
    and two-hop MRR as PH singular values are interpolated toward 1.}
    \label{fig:kge_isometry}
    % % \vspace{-.4cm}
\end{figure}

\paragraph{Single-hop retrieval.}
We train the entity embeddings and relation operators jointly on
individual triples, without a lift. The WN18RR comparison
\citep{dettmers2018conve} provides a reference for single-hop retrieval.
Mean reciprocal rank (MRR) averages the reciprocal ranks of target
entities, H@$k$ is the fraction of targets ranked in the top $k$, and
mean rank (MR) averages their ranks. With SIGReg and InfoNCE
(Eq.~\eqref{eq:nce}), PH-4 reaches 0.519 MRR versus 0.488 for QuatE
(Table~\ref{tab:wn18rr-key}). RAA-KGC reports approximately 0.60 MRR on
WN18RR using entity text \citep{yuan2025raa}. Expanded WN18RR
comparisons and contrastive settings are given in
Tables~\ref{tab:wn18rr-operators} and~\ref{tab:contr}.

On FB15k \citep{bordes2013transe}, MRR rises monotonically from 0.435 to
0.592 over the tested contrastive weights, with no saturation
(Appendix~\ref{sec:kge-additional}). Known inverse-relation leakage
between training and test sets inflates the absolute scores
\citep{toutanova2015observed}.

\paragraph{Relation composition.}
The single-hop genealogy experiment uses a 90/10 split of individual
triples. Across three seeds, MRR is $0.81\pm0.06$ for PH-4 with shared
mixing matrices, 0.63 for rotation, and 0.62 for both the dense matrix and
fixed-Hamilton quaternion. PH-4 with independent mixing matrices reaches
0.78 MRR.

The two-hop genealogy experiment withholds entire target relations.
We train on individual triples without a lift or supervision on paths,
rules, or queries. At test time, we apply the composed operator to the
source embedding and rank candidate entities for the withheld relation.
Applying the parent operator first and the sibling operator second
retrieves aunts and uncles, with MRR 70--180 times that of an identity-map
baseline across operator families. Rotation gives the highest two-hop MRR.

In a separate diagnostic, we ask which relation corresponds to the
composition. We fit a reference operator for each candidate relation and
compare the composed operator with these references to rank the relations.
For the PH compositions, the target relation ranks first.

PH detects corrupted edges with 96--100\% accuracy and identifies the
entity types in a rule's domain with an area under the ROC
curve (AUC) of up to 0.95. An inverse-consistency ablation reduces round-trip
error four- to fivefold, lowers two-hop MRR by 0.08--0.10, and worsens
mean rank on the involution diagnostic by roughly eightfold in the PH-2
configuration. We omit this loss in the reported composition comparison.

On the WN18RR hypernym subgraph, we apply a single hypernym operator $k$
times to retrieve ancestors at exactly depth $k$. Rotation gives
near-perfect retrieval up to a capacity-dependent horizon, followed by
a sharp decline. The other learned operators decline more gradually, with
PH retaining the strongest retrieval at longer horizons.

% \begin{table}[tbp]
% \centering
% \caption{Inverse-loss ablation with
% $\lambda_{\mathrm{inv}}=1.0$. The loss improves the explicitly supervised
% inverse and round-trip criteria but degrades two- and three-hop MRR and the
% separately evaluated involution criterion.}
% \label{tab:inverse-op}
% \begin{tabulary}{\linewidth}{lllLL}
% \toprule
% Metric & PH-2 & PH-2 \textbf{+inv} & PH-4 & PH-4 \textbf{+inv} \\
% \midrule
% 1-hop MRR $\uparrow$ & 0.518 & 0.514 & 0.517 & 0.515 \\
% path k=2 (MRR) $\uparrow$ & 0.473 & 0.389 & 0.491 & 0.395 \\
% path k=3 (MRR) $\uparrow$ & 0.264 & 0.224 & 0.254 & 0.210 \\
% inverse MR $\downarrow$ & 1.2 & \textbf{1.0} & 1.1 & \textbf{1.0} \\
% round-trip err $\downarrow$ & 0.249 & \textbf{0.058} & 0.287 & \textbf{0.055} \\
% involution MR $\downarrow$ & 630 & 5285 & 302 & 4200 \\
% involution H@1 $\uparrow$ & 0.505 & 0.493 & 0.518 & 0.498 \\
% commutator & 29.2 & 36.5 & 27.8 & 41.4 \\
% \bottomrule
% \end{tabulary}
% \end{table}

\paragraph{Geometry controls.}
Figure~\ref{fig:kge_isometry} reports three controls on genealogy at
$d=64$. Panel~A compares operator parameterizations and orthogonality.
Using a rotation in \(\mathrm{SO}(d)\) constructed from a PH-parameterized
generator raises
two-hop MRR from $0.222\pm0.039$ to $0.264\pm0.011$. Both configurations
reach MRR 1 on single-hop training triples. Directly trained
exponential-map and Cayley rotations reach two-hop MRR of
$0.481\pm0.016$ and $0.407\pm0.027$, respectively. Rescaling PH operators
to unit spectral radius changes two-hop MRR by about $4\times10^{-6}$
at most. Cosine scoring is invariant to positive query rescaling.

Panel~B refits the same rotation family on two sets of frozen entity
embeddings. Two-hop MRR is $0.484\pm0.003$ on rotation-trained embeddings
and $0.157\pm0.025$ on PH-trained embeddings. The continuous one-step
fits differ between these conditions, so the two-hop comparison reflects
the tested representations and their resulting fits.

Panel~C changes the singular values of the trained PH operators without
refitting. As the singular values are interpolated toward one, MRR
declines on both held-out single-hop triples and two-hop queries.

\paragraph{Lift ablation.}
We fit new single-hop relation operators on frozen genealogy entity
embeddings, either directly or jointly with a nonlinear lift. PH-4
reaches 0.30 MRR directly and 0.90 MRR with the lift. The dense matrix
reaches 0.82 MRR in the direct configuration. On WN18RR, the lift variants
achieved single-hop MRR close to that of the no-lift reference
(Table~\ref{tab:lift-ablation} in the supplementary material).

% VERIFIED vs joe-runs/hols/results (3 seeds each): frozen no-lift one-hop MRR:
%   matop 0.818, rot 0.659, ph2 0.598, ph4_ind 0.302, ph4_shared 0.296, quat 0.243
%   (family order FLIPS vs end-to-end WN18RR; "fails outright" is PH-specific -- matop is fine frozen)
% frozen WITH jointly trained lift: ph4_shared 0.904-0.908 (best in study), ph4_ind 0.887,
%   ph2 0.869, matop 0.865, quat 0.856, rot 0.756, filmr 0.328 (r128: 0.65 -- lift does not rescue conformal)
% When massaging: label the task ("frozen genealogy, one hop") and scope the
% necessity claim to PH; end-to-end genealogy val baseline is 0.81.

\begin{figure}[!b]
\centering
\includegraphics[width=.82\columnwidth]{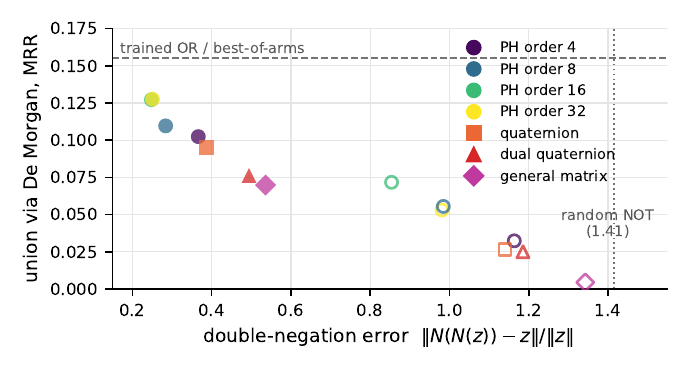}
% \vspace{-.5cm}
\caption{Held-out union MRR via De Morgan composition versus
double-negation error on FB15k-237. Points show the best configurations,
averaged over three seeds, with spread smaller than the markers. Filled
markers indicate NOT-first training, and open markers indicate joint
training. Runs that diverged without norm control are excluded. The
dashed line gives the reference for directly trained union and
best-of-branches scoring. The horizontal axis measures the relative change
in the input embedding after applying negation twice. The dotted line
at \(\sqrt{2}\) marks the distance between orthogonal unit vectors.}
\label{fig:demorgan}
% \vspace{-.35cm}
\end{figure}

\paragraph{Logical-query composition.}
On FB15k-237, we freeze the entity embeddings and relation operators
from the retrieval checkpoint and learn a nonlinear lift and operators
for intersection and negation. Prior work represents logical queries
using points, boxes, beta distributions, or compositions of scores
\citep{hamilton2018embedding,ren2020query2box,ren2020beta,arakelyan2021complex}.
We compose operators directly in the lifted space. For intersection and
negated-intersection queries, we mask known training answers among
sampled entity negatives. VISReg \citep{wu2026visreg} applies a sliced
Wasserstein term to sampled lifted entity embeddings.

Joint training fits the lift and both operators together. NOT-first
training fits the lift and negation on complement queries using member
negatives, then fits intersection with the lift and negation frozen.
We withhold union queries from the De Morgan path during training and
evaluate them by $A\lor B=\lnot(\lnot A\land\lnot B)$.
Figure~\ref{fig:demorgan} compares both setups with the union reference.
With NOT-first training, increasing PH order beyond 16 gives no further
improvement in union MRR.

\section{Conclusion}

We introduced HOpLaS to study how operator parameterization and latent
representations shape repeated application, composition, and reuse.
PH-8 maintained high decoded-class accuracy over repeated applications
on MNIST, and PH yielded the strongest retrieval at longer horizons
when the hypernym operator was applied repeatedly on WN18RR.
On the genealogy graph, PH compositions ranked the target relation
first in the relation-identification diagnostic. Rotations achieved
the highest MRR for two-hop entity retrieval. We also fitted rotations with
the same parameterization separately on two sets of frozen entity embeddings.
Two-hop MRR was higher on embeddings originally learned with rotations than
on those originally learned with PH. In a separate experiment, learning a
new lift enabled reuse of a frozen PH-8 operator trained on MNIST for
Fashion-MNIST. Extending HOpLaS to predict distributions over latent
representations would allow relations with multiple valid successors
to be modeled explicitly.

% Add verified funding and acknowledgments with the template's ack environment.
\small
\bibliographystyle{plain}
\bibliography{references}

\clearpage
\normalsize
\appendix

\section{Supplementary Material}
Here we provide additional details of run configurations, parameter sweeps, and illustrations.

\subsection{Loss Details}
\label{sec:loss-details}

\paragraph{SIGReg settings.}
Equation~\eqref{eq:sigreg} uses $M=256$ random projections. We approximate
each integral by trapezoidal quadrature with 17 uniformly spaced
frequency points on $[-5,5]$.

\paragraph{Moment matching.}
Let $c$ index the groups of paired embeddings in the batch, and let
$I_c$ contain the pair indices in group $c$. Groups are defined by
source class for images and by relation for knowledge graphs.
Let $C$ be the set of groups that contain at least two pairs. For $c\in C$,
write $N_c=|I_c|$. The transformed embeddings have mean
$\boldsymbol{\mu}_u^c=N_c^{-1}\sum_{i\in I_c}\mathbf{u}_i$ and sample covariance
\[
    \boldsymbol{\Sigma}_u^c
    = \frac{1}{N_c-1}\sum_{i\in I_c}
      (\mathbf{u}_i-\boldsymbol{\mu}_u^c)
      (\mathbf{u}_i-\boldsymbol{\mu}_u^c)^{\top},
\]
where the vectors in the outer product are written as columns.
Define the target mean $\boldsymbol{\mu}_v^c$ and sample covariance
$\boldsymbol{\Sigma}_v^c$ by replacing $\mathbf{u}_i$ with $\mathbf{v}_i$.
The loss uses the Euclidean vector norm $\|\cdot\|_2$, the Frobenius
matrix norm $\|\cdot\|_F$, and a covariance weight $\eta_{\mathrm{cov}}$:
\begin{equation}
    \mathcal{L}_{\mathrm{Mom}}
    = \frac{1}{|C|}\sum_{c\in C}
      \left(
        \|\boldsymbol{\mu}_u^c-\boldsymbol{\mu}_v^c\|_2^2
        + \eta_{\mathrm{cov}}\,
          \|\boldsymbol{\Sigma}_u^c-\boldsymbol{\Sigma}_v^c\|_F^2
      \right).
    \label{eq:mommatch}
\end{equation}
The implementation omits groups with fewer than two pairs and returns
zero if no group qualifies. In the diagonal configuration, the covariance
term is replaced by the squared Euclidean distance between vectors of
coordinate-wise variances computed with denominator $N_c$.

\paragraph{Contrastive settings.}
The image and single-hop knowledge-graph trainers use $\tau=0.05$ by
default for Eq.~\eqref{eq:nce} when the contrastive term is enabled.
The WN18RR PH calibration run with $\lambda_{\mathrm{neg}}=0.20$ sets
$\tau=0.05$ explicitly.

%\clearpage

\subsection{Reflection Experiments}

\begin{table}[!htbp]
\centering
\caption{Contrastive-weight sweep for joint successor and reflection training
on MNIST latents. Values are reflection-fit error after 400 epochs (lower is
better). After 1000 epochs, differences among PH orders are within the observed
run-to-run variation.}
\label{tab:neg-lever-dihedral}
\begin{tabulary}{\linewidth}{llLL}
\toprule
$\lambda_{\text{neg}}$ & PH-2 & PH-4 & PH-8 \\
\midrule
0 & 0.0188 & 0.0199 & 0.0170 \\
\textbf{0.03} & \textbf{0.0114} & \textbf{0.0119} & \textbf{0.0107} \\
0.1 & 0.0161 & 0.0138 & 0.0133 \\
0.3 & 0.0278 & 0.0287 & 0.0224 \\
1.0 & 0.0214 & 0.0237 & 0.0226 \\
\bottomrule
\end{tabulary}
\end{table}

% cbd47311

\begin{table}[!htbp]
\centering
\caption{Effect of stronger contrastive repulsion on the reflection task.
Above $\lambda_{\mathrm{neg}}\approx0.1$, reconstruction error and the ratio
of transformed to target spread increase even when latent reflection-fit error
changes little. A ratio of 1 indicates matched spread.}
\label{tab:ood-ceiling}
\begin{tabulary}{\linewidth}{llLL}
\toprule
$\lambda_{\text{neg}}$ & reflection fit $\downarrow$ & recon $\downarrow$ & spread ratio ($\to$1 ideal) \\
\midrule
0.03 & 0.012 & 0.019 & \textbf{1.07} \\
0.1 & 0.014 & 0.029 & 1.21 \\
0.3 & 0.029 & 0.047 & 1.29 \\
1.0 & 0.024 & 0.073 & 1.96 \\
\bottomrule
\end{tabulary}
\end{table}

\begin{table}[!htbp]
\centering
\caption{Reflection-only ablation on the ordered line dataset. The table
records the learned solution as operational dimension and regularization
change. At $d=16$, pair identification yields low one-step loss without the
intended global arrangement.}
\label{tab:nd-ladder}
\begin{tabulary}{\linewidth}{rllL}
\toprule
$d$ & unit norm & outcome & interpretation \\
\midrule
2 & yes & target learned & $\mathbb{S}^{1}$ strongly constrains the available geometry; this special case does not generalize. \\
4 & no & target learned & operator weight decay and two operator updates per lift update favor a simple involution. \\
16 & no & pair-fold solution & paired inputs become nearly identified, satisfying one-step fit; aggregate SIGReg and moment matching do not distinguish this arrangement, while reconstruction only opposes exact identification. \\
\bottomrule
\end{tabulary}
\end{table}

%\clearpage

\subsection{Knowledge-Graph Experiments}
\label{sec:kge-additional}
On FB15k, increasing $\lambda_{\mathrm{neg}}$ over the tested range raises MRR
from 0.435 to 0.592 without saturation. FB15k contains inverse-relation
leakage across train and test splits \citep{toutanova2015observed}, so these
absolute scores are inflated; we use the experiment only to show sensitivity
to contrastive weight. On the synthetic genealogy graph, the three-seed
one-hop MRR values are $0.81\pm0.06$ for shared-structure PH-4, 0.63 for the
rotation, and 0.62 for both dense and fixed-Hamilton quaternion operators.
Independent PH structure matrices give 0.78 MRR.
\begin{figure}[!htbp]
\centering
\includegraphics[width=.75\linewidth,]{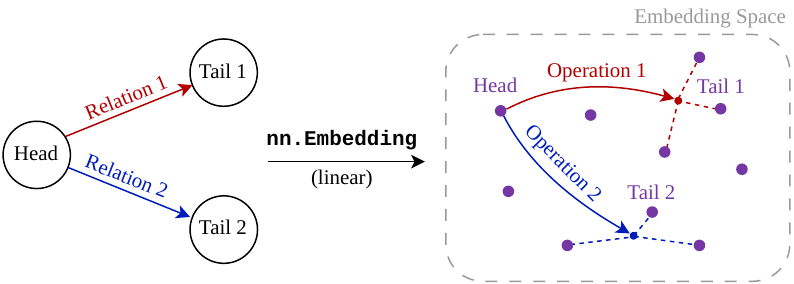}
% \vspace{-.1cm}
\caption{Knowledge-graph retrieval. Entity vectors are learned jointly with
relation operators. For a query $(h,r,?)$, all entity vectors are ranked by
similarity to $\op_r(\mathbf{h}_{\mathrm{head}})$; filtered evaluation removes other known
correct tails.}
\label{fig:kge-diag}
\end{figure}

\begin{table}[!htbp]
\centering
\caption{Reported single-hop link prediction results on WN18RR.
The PH and frozen Hamilton quaternion configurations use $d=512$, a
batch size of 8192, SIGReg, $\lambda_{\mathrm{neg}}=0.20$, and cosine
scoring. These rows report results across three seeds.}
\label{tab:wn18rr-operators}
\setlength{\tabcolsep}{4.5pt}
\begin{tabular}{lccccc}
\toprule
operator & MRR $\uparrow$ & H@1 $\uparrow$ & H@3 $\uparrow$ & H@10 $\uparrow$ & MR $\downarrow$ \\
\midrule
PH-2 & 0.5166\,{\scriptsize$\pm$0.0009} & 0.4682\,{\scriptsize$\pm$0.0012} & 0.5361 & 0.6126 & 1717 \\
\textbf{PH-4 (best)} & \textbf{0.5186}\,{\scriptsize$\pm$0.0010} & \textbf{0.4698}\,{\scriptsize$\pm$0.0016} & 0.5377 & 0.6163 & 1542 \\
PH-8 & 0.5168\,{\scriptsize$\pm$0.0016} & 0.4665\,{\scriptsize$\pm$0.0027} & 0.5362 & 0.6146 & 1475 \\
Kingdon quaternion & 0.5081\,{\scriptsize$\pm$0.0012} & 0.4603\,{\scriptsize$\pm$0.0017} & 0.5249 & 0.6029 & 1848 \\
Frozen Hamilton quaternion & 0.5076\,{\scriptsize$\pm$0.0007} & 0.4594\,{\scriptsize$\pm$0.0007} & 0.5255 & 0.6014 & 1874 \\
\midrule
Exponential-map FiLMR (rank 16) & 0.2449\,{\scriptsize$\pm$0.0016} & 0.0454\,{\scriptsize$\pm$0.0016} & 0.4047 & 0.5588 & 1449 \\
Translation & 0.2137\,{\scriptsize$\pm$0.0004} & 0.0215\,{\scriptsize$\pm$0.0007} & 0.3583 & 0.5333 & 1309 \\
\midrule
QuatE (published) & 0.488 & 0.438 & 0.508 & 0.582 & 2314 \\
\bottomrule
\end{tabular}
\end{table}

\begin{table}[!htbp]
\centering
\caption{Contrastive-weight sweep on WN18RR (PH-2, $d=512$; all other
settings fixed).}
\label{tab:contr}
\begin{tabulary}{\linewidth}{llllLL}
\toprule
$\lambda_{\mathrm{neg}}$ & test MRR $\uparrow$ & H@1 $\uparrow$ & H@3 $\uparrow$ & H@10 $\uparrow$ & MR $\downarrow$ \\
\midrule
0 & 0.457 & 0.395 & 0.487 & 0.573 & $\sim1300$ \\
0.003 & 0.4645 & 0.402 & 0.497 & 0.576 & 1236 \\
0.01 & 0.4746 & 0.414 & 0.504 & 0.585 & 1233 \\
0.03 & 0.489 & 0.431 & 0.519 & 0.592 & \textbf{1180} \\
0.20 (best) & \textbf{0.5151} & \textbf{0.4665} & \textbf{0.5327} & \textbf{0.6151} & 1749 \\
\bottomrule
\end{tabulary}
\end{table}

\begin{table}[!htbp]
\centering
\caption{Lift ablation for one-hop WN18RR retrieval. When entity vectors are
learned end to end, lift variants remain close to the no-lift reference; the
high-learning-rate variant peaks early and later diverges.}
\label{tab:lift-ablation}
\begin{tabulary}{\linewidth}{lllL}
\toprule
setup & MRR $\uparrow$ & H@1 $\uparrow$ & note \\
\midrule
reference (no lift) & 0.5166 & 0.4682 & 4-seed mean \\
+ lift, jointly trained & 0.5173 & 0.4699 & freeze-100 warm start, lift lr 0.001 \\
+ lift on \textbf{frozen} reference entities & 0.5179 & 0.4696 & OpLaS with frozen entity embeddings \\
+ lift, lr 0.01 & \textbf{0.5181} @ ep140 & --- & best peak, then \textbf{diverged} ~ep170 \\
\bottomrule
\end{tabulary}
\end{table}

\begingroup
\makeatletter
\setlength{\@fptop}{0pt}
\setlength{\@fpsep}{\floatsep}
\setlength{\@fpbot}{0pt plus 1fil}
\makeatother
\clearpage
\endgroup

\end{document}